\pdfoutput=1
\documentclass[11pt,a4paper]{article}

\usepackage[utf8]{inputenc}
\usepackage[T1]{fontenc}
\usepackage{lmodern}
\usepackage{microtype}

\usepackage[margin=1in]{geometry}

\usepackage{amsmath,amsfonts,amssymb}

\usepackage{graphicx}
\usepackage{caption}
\usepackage{subcaption}
\usepackage{adjustbox}

\usepackage[table]{xcolor}
\usepackage{booktabs}
\usepackage{multirow}
\usepackage{tabularx}
\usepackage{array}
\usepackage{makecell}

\newcolumntype{Y}{>{\raggedright\arraybackslash}X}

\usepackage{pgfplots}
\pgfplotsset{compat=1.18}

\usepackage{authblk}
\usepackage{cite}

\usepackage[colorlinks=true,allcolors=blue]{hyperref}

\title{\textbf{Milliseconds Matter: Pushing YOLO to the Limit
for Real-time Object Detection}}

\author[1]{Çağlayan Can Çakırgöz%
\thanks{Corresponding author: 
\href{mailto:ccanacikgoz@aselsan.com.tr}
{ccanacikgoz@aselsan.com.tr}}}

\author[1]{Sefa Burak Okcu}
\author[1]{Cevahir Çığla}

\affil[1]{Aselsan Inc., Yenimahalle, Ankara, Türkiye}

\date{}

\begin{document}

\maketitle

\begin{abstract}
This study focuses on optimizing object detection networks 
for real-time performance in edge devices, specifically 
targeting the YOLO family (YOLOv5, YOLOv8, and YOLOv10). 
Our experiments were structured into three key stages: 
pre-processing, model execution, and post-processing. 
Notable improvements include manipulations of resize and 
activation functions, along with transferring max-class 
score and index evaluations from the CPU to the NPU. 
These optimizations significantly accelerate the object 
detection process with minimal accuracy trade-offs, 
enhancing real-time performance, and making the system 
more suitable for low-latency applications, such as 
security and intelligent transportation systems.
\end{abstract}


% Continue with the Introduction section

% ---------------------------------------------------------------------------------------------------------------------------------------------------

\section{INTRODUCTION}
\label{sec:introduction}
Computer vision has seen a notable progression with the rise of deep learning, particularly in the domain of object detection. Thanks to the novel contributions coming out each year, real-time object detection has become an inseparable component for various applications such as autonomous driving, robotics, and video surveillance. Despite these advancements, achieving optimal end-to-end performance for object detectors still remains a challenge, especially in deployment on edge devices. Therefore, to meet the latency constraints for real-time applications, more emphasis is being placed on the implementation of faster object detectors. 

The You Only Look Once\cite{YOLOv1} (YOLO) family currently stands out as the dominant approach among object detectors. Its architecture has evolved significantly since it first came out in 2015, with each new version more innovative than before. For example, YOLOv8\cite{YOLOv8} integrates the anchor-free paradigm, and YOLOv10\cite{YOLOv10} implements an NMS-free architecture, which aims to completely eliminate the post-processing bottleneck.

Despite these advancements in model architecture, the deployment of YOLO models on hardware accelerators still reveals new challenges because the overall performance of a detection system is not only determined by the execution speed of the model. When deployed in specialized hardware accelerators like neural processing units (NPUs) or application specific integrated circuits (ASICs), a significant performance gap often arises between the theoretical maximum throughput and the actual system performance. This discrepancy is mainly due to computational bottlenecks that occur outside the core model execution stage, specifically, in the pre-processing and post-processing stages. They are often offloaded to the CPU, resulting in a performance imbalance that underutilizes the full potential of NPU.

This paper addresses these bottlenecks by proposing optimizations for different stages of an object detection pipeline, namely pre-processing, model execution, and post-processing. The proposed approaches better exploit the full potential of hardware accelerators, and achieve more efficient YOLO pipelines. We provide a comprehensive analysis of these optimizations in three YOLO variants (YOLOv5\cite{YOLOv5}, YOLOv8\cite{YOLOv8} and YOLOv10\cite{YOLOv10}), and quantify the improvements in terms of latency and precision.

% ---------------------------------------------------------------------------------------------------------------------------------------------------

\section{RELATED WORK}
\label{sec:related_work}
Traditional object detectors were based on shallow machine learning algorithms that work with hand-crafted features such as the histogram of oriented gradients\cite{HoG} (HoG), the scale-invariant feature transform\cite{SIFT} (SIFT), and the speeded up robust features\cite{SURF} (SURF). With the rise of deep learning, object detectors based on the convolutional neural network\cite{CNN} (CNN) quickly became the state-of-the-art methods. The infamous R-CNN family (R-CNN\cite{RCNN}, Fast R-CNN\cite{Fast_RCNN}, and Faster R-CNN\cite{Faster_RCNN}) achieved a great improvement in precision, yet they were too slow for real-time applications because of their two-stage architectures. Soon after, YOLO\cite{YOLOv1} was introduced in 2015 as the first CNN-based one-stage detector. Its novel architecture achieved considerably higher speed than the R-CNN family, making real-time object detection practical for the first time.

Since its first introduction, the YOLO family has evolved continuously. YOLOv2\cite{YOLOv2} introduced innovations such as batch normalization and anchor boxes, which improved precision while maintaining speed. YOLOv3\cite{YOLOv3} employed a powerful backbone named Darknet-53 and three different detection heads in order to be able to detect small objects better. YOLOv4\cite{YOLOv4} introduced the CSPDarknet backbone and the Mosaic data augmentation. It also used PANet\cite{PANet} for the neck and CIoU loss\cite{CIoU_Loss} for training. YOLOv5 further refined the YOLOV4 architecture with PyTorch\cite{PyTorch} framework, making it easier to modify, export, and deploy for different frameworks such as Open Neural Network Exchange\cite{ONNX} (ONNX), TensorRT\cite{TensorRT} and CoreML\cite{CoreML}. Therefore, YOLOv5\cite{YOLOv5} is still one of the most popular and widely used YOLO variants. YOLOv8\cite{YOLOv8} employed the anchor-free paradigm. Anchor-based methods find predictions for each anchor at every grid cell, whereas anchor-free methods predict one box per grid cell, making inference faster and memory-efficient. YOLOv10\cite{YOLOv10}, one of the most recent YOLO models, addressed the bottleneck caused by non-maximum suppression (NMS) and implemented an NMS-free architecture. By eliminating NMS, YOLOV10\cite{YOLOv10} achieves true end-to-end efficiency. The comparison of the most popular YOLO versions (YOLOv5, YOLOv8, and YOLOv10) is presented in the Table \ref{table:comparison_of_yolo_versions}.

% ------------------ TABLE YOLO Comparison ------------------
\begin{table*}[ht]
\centering
\caption{Comparison of YOLO versions.}
\label{table:comparison_of_yolo_versions}
\setlength{\tabcolsep}{4pt} % reduce column spacing
\renewcommand{\arraystretch}{1.75} % increase row spacing
\begin{tabularx}{\textwidth}{lYYY} % use Y columns instead of X
\hline
\textbf{Feature/Version} & \textbf{YOLOv5} & \textbf{YOLOv8} & \textbf{YOLOv10} \\
\hline
\textbf{Backbone} & CSPDarknet & C2f & C2f, Spatial-channel decoupled downsampling \\
\textbf{Head} & Anchor-based, coupled & Anchor-free, decoupled & NMS-free, consistent dual assignment \\
\textbf{Activation} & SiLU (default) & SiLU (default) & SiLU (default) \\
\textbf{Postprocessing} & Traditional NMS & Traditional NMS & No NMS needed \\
\textbf{Target Application} & Scalable, general-purpose detection for edge devices & Unified API for detection, segmentation, and classification & End-to-end efficient detection for maximum throughput and low latency \\
\hline
\end{tabularx}
\end{table*}
% ------------------ TABLE YOLO Comparison ------------------

The deployment of object detectors on edge devices requires optimization of inference latency under limited resources. Therefore, most embedded systems integrate specialized accelerators, such as NPUs, along with traditional CPUs and GPUs, so as to satisfy the latency and power constraints of edge applications. Consequently, many recent studies have focused on hardware acceleration and heterogeneous processing. For example, Jeong et al. demonstrates that using both GPU and NPU in parallel can significantly improve throughput for deep learning inference\cite{HeterogenousProcessors}. Lane et al. decomposes large deep learning models into smaller units that can be executed efficiently across heterogeneous processors on resource-constrained mobile devices\cite{SoftwareAccelerator}.

Despite these improvements in model architectures and hardware accelerators, significant performance bottlenecks persist in the pre-processing and post-processing stages. Although pre-processing methods such as resizing, scaling, color space conversion, and normalization are essential for the model precision, they also increase the computational overhead with the increasing input resolution. Moreover, since resizing tends to distort the aspect ratio, the letterboxing strategy is often used. However, it brings additional latency since the zero padded regions are also processed by the model. The greatest acceleration for these pre-processing methods comes from hardware-based solutions. For instance, frameworks such as OpenVINO\cite{openvino_toolkit} integrate pre-processing directly into the inference graph. By dynamically distributing tasks across CPUs, GPUs, or NPUs, it becomes possible to minimize bottlenecks and maximize throughput.

Since object detectors like YOLO output hundreds of overlapping bounding boxes per object, NMS is used to select the most representative ones. Despite being effective in precision, the sequential nature of NMS makes it a critical computational bottleneck that dominates the inference latency, especially when the model execution speed is high. In order to overcome these limitations, Soft-NMS\cite{SoftNMS} reduces the confidence score of overlapping boxes rather than directly discarding them, which improves precision without increasing computational complexity. For high-performance use cases, hardware-accelerated solutions have also emerged. GPUs can handle thousands of detections efficiently\cite{GPU_nms}, while FPGA-based pipelined NMS algorithms\cite{FPGAheterogenous} eliminate sequential dependencies by running in conjunction with inference. These studies show that throughput maximization requires addressing the NMS bottleneck through not only algorithmic methods but also hardware-based solutions.

% ------------------------------------------------------------------------------------------------------------------

\section{MOTIVATION}
\label{sec:motivation}

There is a growing demand for real-time object detection in edge computing environments such as smart cameras, autonomous navigation, and industrial inspection. For these applications, low latency is critical as it directly affects safety, efficiency, and overall user experience. However, most studies emphasize improving only the FPS of model execution, and overlook the total pipeline latency. While modern NPUs provide substantial acceleration for neural network inference, the deployment of object detection models still faces bottlenecks in the pre-processing and post-processing stages, since they are often executed on the CPU.

We identify three specific bottlenecks across the YOLO pipeline. First, in the pre-processing stage, letterboxing is used for rescaling the input image, as it preserves the aspect ratio. This approach improves detection performance; however, zero padding increases the model's input and output sizes, and hence the inference latency. Second, most models employ complex, yet time-inefficient, activation functions to achieve marginal gains. Although activation functions are rarely the main focus of optimization, they are applied repeatedly across the network and therefore contribute significantly to the inference latency. Third, the maximum classification score is evaluated on the CPU during the post-processing stage. When the number of classes is high, as in the COCO dataset\cite{COCO}, this evaluation can be responsible for most of the inference latency. As presented in Table \ref{table:typical_yolo_timings}, post-processing accounts for 64.48\% and 67.34\% of the total inference time for the YOLOv8m and YOLOv10m models, respectively, undermining the gains of NPU acceleration.

% ------------------ FIGURE Flowchart ------------------
\begin{figure}[t]
    \centering
    \includegraphics[width=\linewidth]{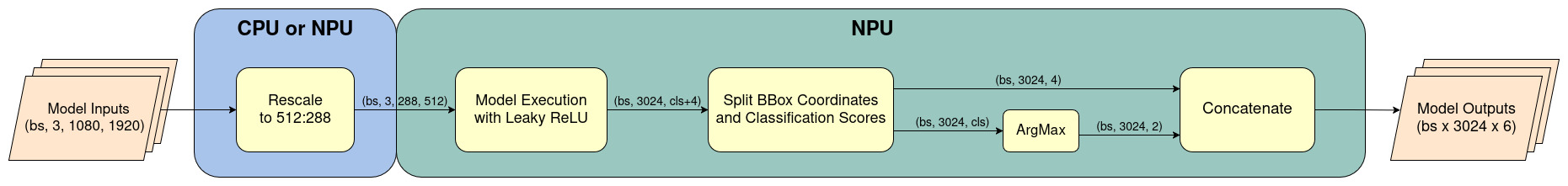}
    \caption{An example flowchart of the proposed approach in YOLOv8 and YOLOv10. \textit{bs} and \textit{cls} refer to batch size and number of classes, respectively.}
    \vspace{10pt} % Add space after caption
    \label{fig:flowchart_of_the_proposed_approach}
\end{figure}
% ------------------ FIGURE Flowchart ------------------

% ------------------ TABLE Typical Timing ------------------
\begin{table*}[t]
\centering
\caption{Inference times of the given YOLO models measured on our edge device.}
\label{table:typical_yolo_timings}
\resizebox{1.0\textwidth}{!}{%
\begin{tabular}{cccc|cccc}
\toprule
\textbf{Model} &
\makecell{\textbf{Activation} \\ \textbf{Function}} &
\makecell{\textbf{Input} \\ \textbf{Size}} &
\makecell{\textbf{Number of} \\ \textbf{Classes}} &
\makecell{\textbf{Pre-processing} \\ \textbf{(ms)}} &
\makecell{\textbf{Model Execution} \\ \textbf{(ms)}} &
\makecell{\textbf{Post-processing} \\ \textbf{(ms)}} &
\makecell{\textbf{Total} \\ \textbf{(ms)}}
\\
\midrule
YOLOv5m  & SiLU & 640x640 & 80 & 29.33 & 87.22 & 15.57  & 132.12 \\
YOLOv8m  & SiLU & 640x640 & 80 & 30.88 & 56.89 & 159.30 & 247.07 \\
YOLOv10m & SiLU & 640x640 & 80 & 29.85 & 46.73 & 157.89 & 234.47 \\ 
\bottomrule
\end{tabular}%
}
\end{table*}
% ------------------ TABLE Typical Timing ------------------

In this research, our purpose is to address these bottlenecks by optimizing the precision and latency of an object detection pipeline that runs on an edge device equipped with an NPU. We evaluated these optimizations through extensive experiments and demonstrated their effectiveness and benefits.

% ------------------------------------------------------------------------------------------------------------------

\section{THE PROPOSED APPROACH}
\label{sec:proposed_approach}

Our proposed methods are intended to bridge the gap between the theoretical throughput of object detectors and their real-time performance on edge devices empowered with NPUs. Although we conducted our experiments on three YOLO versions (YOLOv5, YOLOv8, and YOLOv10), our approaches are model-agnostic and can easily be extended to different object detection architectures as well. Finally, we assume that the images input to the edge device have constant dimensions, which are also known before exporting the trained models to edge device specific format.

The pipeline, illustrated in Figure \ref{fig:flowchart_of_the_proposed_approach}, consists of three key steps, each targeting a specific source of computational overhead: input pre-processing, model architecture, and output post-processing.

The first step optimizes the input pre-processing stage. When the input images have variable sizes, they should be zero padded to become square so that the aspect ratio of the original image is preserved after rescaling. However, by using a fixed input size in our application, we eliminate the necessity of zero padding. Therefore, we propose exporting the trained models with an input size matching the aspect ratio of the input images. For example, the model input size can be chosen as 512x288 or 640x360 for 1920x1080 images, which allows us to directly rescale (e.g., using bilinear interpolation) the input images to the model input size and still preserve the aspect ratio. Without zero padding, the input and output sizes become smaller, which profoundly decreases the model execution latency.

The second step focuses on creating a more hardware-friendly model. YOLO models use the SiLU\cite{SiLU} activation function by default, as it achieves marginally higher precision than the Leaky ReLU. However, it is expensive to compute SiLU due to its use of multiplication and the sigmoid function, making model inference too slow for time-critical applications. On the other hand, Leaky ReLU is easier to compute because of its piecewise linear nature. As a result, we propose replacing SiLU with Leaky ReLU, which significantly reduces the inference latency without a substantial loss in precision.

The final step simplifies the model output to minimize data transfer and post-processing latency. Unlike YOLOv5, the more recent YOLOv8 and YOLOv10 models do not have any objectness score. Therefore, the maximum classification score must be evaluated for each bounding box in the output. Transmitting and processing the entire classification scores for each detection is inefficient because only the maximum score is needed. We propose modifying the last layer of the inference pipeline to perform an argmax and max operation directly on the NPU so that the output is reduced to \texttt{[x\_center, y\_center, width, height, class\_score, class\_index]} for each detection. Consequently, we can eliminate the argmax and max evaluations realized on the CPU, which drastically reduces the post-processing latency.

% ---------------------------------------------------------------------------------------------------------------------------------------------------

\section{EVALUATION METHODOLOGY}
\label{sec:evaluation_methodology}

We conducted several experiments for each proposed method. At the onset, we started our experiments by training the medium scale YOLO models with Leaky ReLU and SiLU activation functions. We preferred the Ultralytics\cite{YOLOv8} implementation of the models as they are actively maintained, easy-to-use, and supported with strong deployment flexibility. All models are trained with 640x640 input size for 500 epochs. Next, we exported a total of 30 different models with varying input sizes and inclusion of argmax layers. Finally, we measured, analyzed, and presented the precision and inference latency of the exported models.

% ------------------ FIGURE COCO ------------------
\begin{figure}[t]
    \centering
    % First row (1–6)
    \begin{subfigure}{0.15\textwidth}
        \includegraphics[width=\linewidth,height=2.5cm]{figures/dataset_01.jpg}
    \end{subfigure}
    \begin{subfigure}{0.15\textwidth}
        \includegraphics[width=\linewidth,height=2.5cm]{figures/dataset_02.jpg}
    \end{subfigure}
    \begin{subfigure}{0.15\textwidth}
        \includegraphics[width=\linewidth,height=2.5cm]{figures/dataset_03.jpg}
    \end{subfigure}
    \begin{subfigure}{0.15\textwidth}
        \includegraphics[width=\linewidth,height=2.5cm]{figures/dataset_04.jpg}
    \end{subfigure}
    \begin{subfigure}{0.15\textwidth}
        \includegraphics[width=\linewidth,height=2.5cm]{figures/dataset_05.jpg}
    \end{subfigure}
    \begin{subfigure}{0.15\textwidth}
        \includegraphics[width=\linewidth,height=2.5cm]{figures/dataset_06.jpg}
    \end{subfigure}

    % Second row (7–12)
    \par\medskip
    \begin{subfigure}{0.15\textwidth}
        \includegraphics[width=\linewidth,height=2.5cm]{figures/dataset_07.jpg}
    \end{subfigure}
    \begin{subfigure}{0.15\textwidth}
        \includegraphics[width=\linewidth,height=2.5cm]{figures/dataset_08.jpg}
    \end{subfigure}
    \begin{subfigure}{0.15\textwidth}
        \includegraphics[width=\linewidth,height=2.5cm]{figures/dataset_09.jpg}
    \end{subfigure}
    \begin{subfigure}{0.15\textwidth}
        \includegraphics[width=\linewidth,height=2.5cm]{figures/dataset_10.jpg}
    \end{subfigure}
    \begin{subfigure}{0.15\textwidth}
        \includegraphics[width=\linewidth,height=2.5cm]{figures/dataset_11.jpg}
    \end{subfigure}
    \begin{subfigure}{0.15\textwidth}
        \includegraphics[width=\linewidth,height=2.5cm]{figures/dataset_12.jpg}
    \end{subfigure}

    \caption{Sample images from the MS-COCO 2017 dataset.}
\end{figure}
% ------------------ FIGURE COCO ------------------

\subsection{Datasets}
In our experiments, we used the Microsoft Common Objects in Context (MS-COCO) 2017 dataset. MS-COCO train2017 has 118000 training images, and MS-COCO val2017 has 5000 validation images. Both are annotated with thousands of objects across 80 classes. The diversity of MS-COCO's classes and object scales has made it one of the most widely used datasets in object detection benchmarks. Relying on its generalization power, we trained the YOLO variants on the MS-COCO train2017, and reported precision and latency results on the MS-COCO val2017.

\subsection{Experimental Setup}
%\subsubsection{Integrated Development Environment}
In order to deploy the trained models on the system-on-chip (SoC) platform, they must first be exported to the ONNX format and then converted to a proprietary offline model format optimized for the Neural Processing Unit (NPU) of the chipset. This conversion is performed using the official integrated development environment (IDE) provided for AI development. The IDE provides the following features:
\begin{enumerate}
    \item \textbf{Parsing and Validation:} The ONNX model is parsed to check operator support and compatibility with the NPU.
    \item \textbf{Graph Optimization:} A series of graph-level optimizations are performed such as operator fusion (e.g., fusing Conv-BatchNorm-ReLU into a single operator), constant folding, and data layout transformation which increases the inference efficiency.
    \item \textbf{Quantization:} Post-training quantization is applied to convert FP32 models into INT8 models, which reduces the model size and, in return, increases the inference speed.
    \item \textbf{Offline Model Generation:} The offline model file is a hardware-ready executable that can be loaded and inferred by the AI processing unit.
\end{enumerate}  

By using the IDE's conversion tool, we could further optimize our trained models for lower latency.

% ------------------------------------------------------------------------------------------------------------------

\section{EXPERIMENTAL RESULTS}
\label{sec:experimental_results}

% ------------------ FIGURE Predictions ------------------
\begin{figure*}
\centering
\setlength{\tabcolsep}{4pt} % spacing between columns
\renewcommand{\arraystretch}{1.0} % row spacing
\begin{tabular}{ccc}
% --- Row 1
\includegraphics[width=0.26\textwidth]{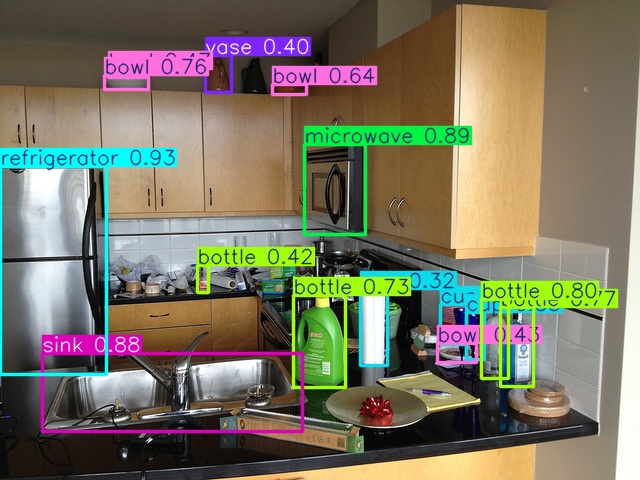} &
\includegraphics[width=0.26\textwidth]{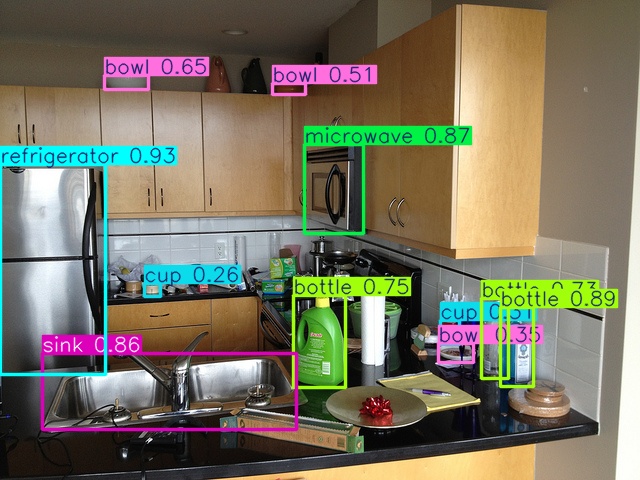} &
\includegraphics[width=0.26\textwidth]{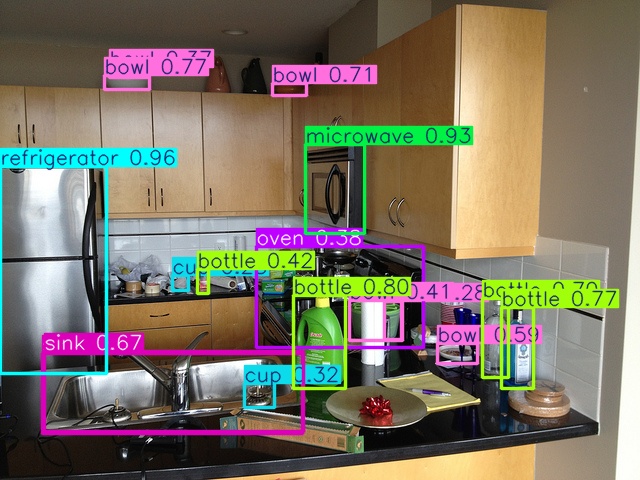} \\
% --- Row 2
\includegraphics[width=0.26\textwidth]{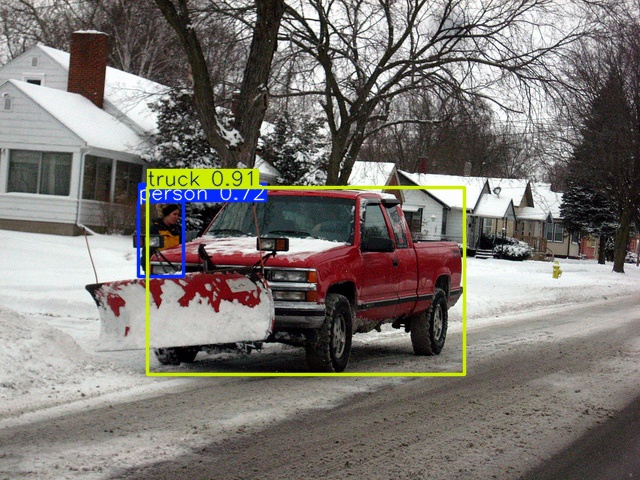} &
\includegraphics[width=0.26\textwidth]{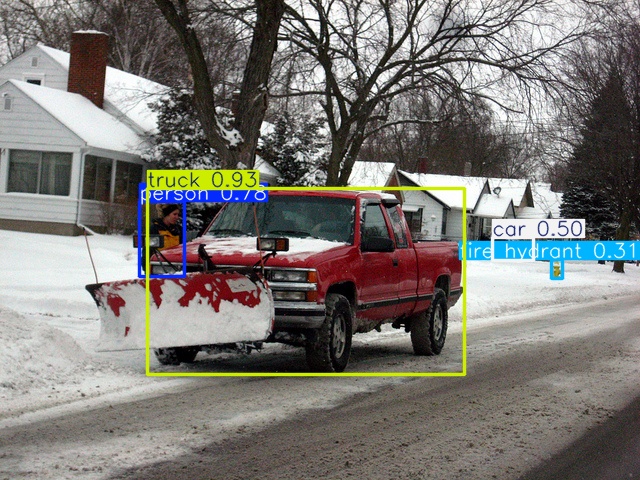} &
\includegraphics[width=0.26\textwidth]{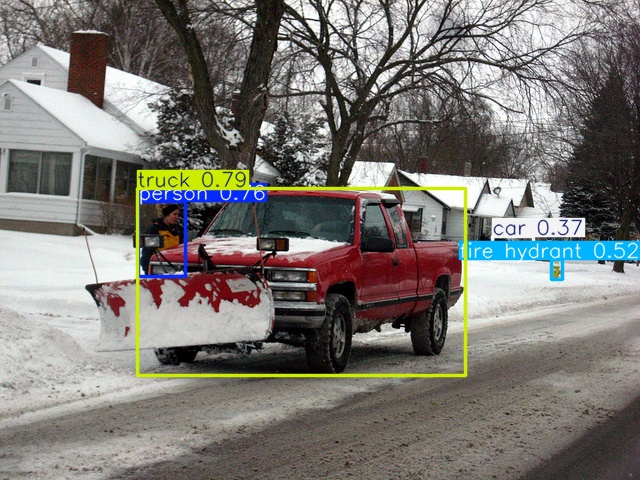} \\
% --- Row 3
\includegraphics[width=0.26\textwidth]{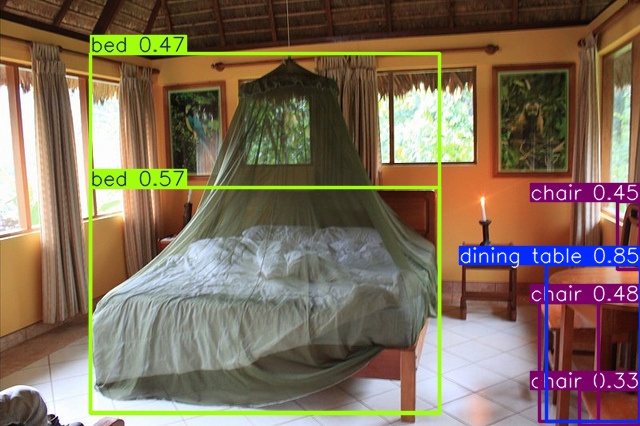} &
\includegraphics[width=0.26\textwidth]{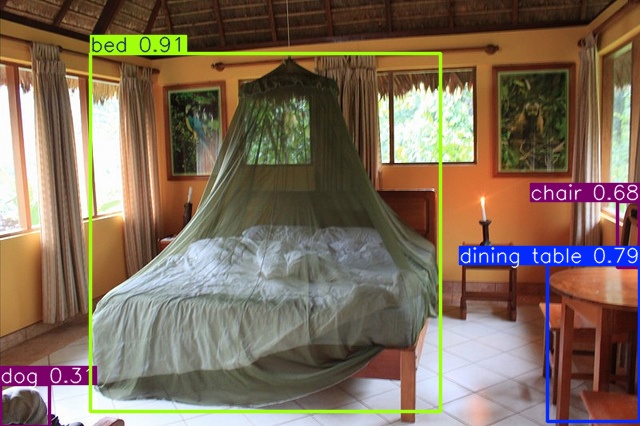} &
\includegraphics[width=0.26\textwidth]{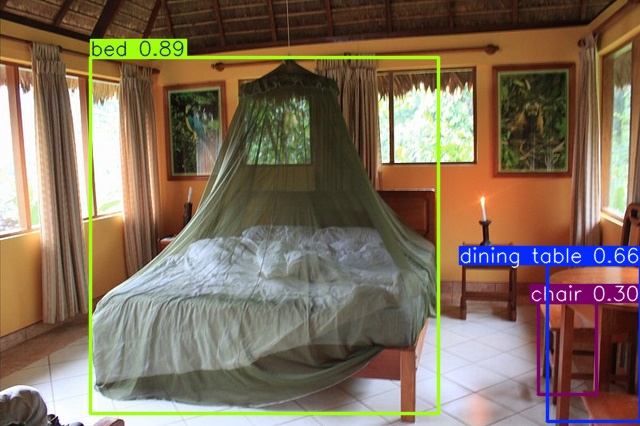} \\
% --- Row 4
\includegraphics[width=0.26\textwidth]{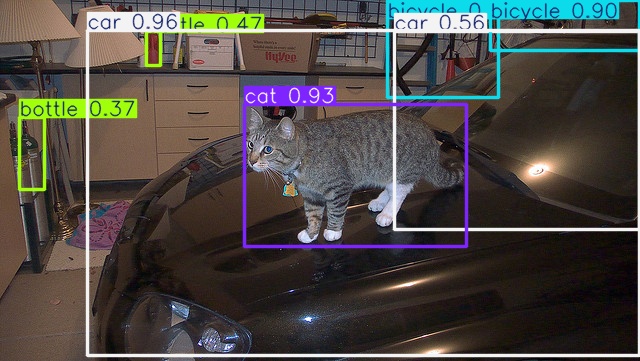} &
\includegraphics[width=0.26\textwidth]{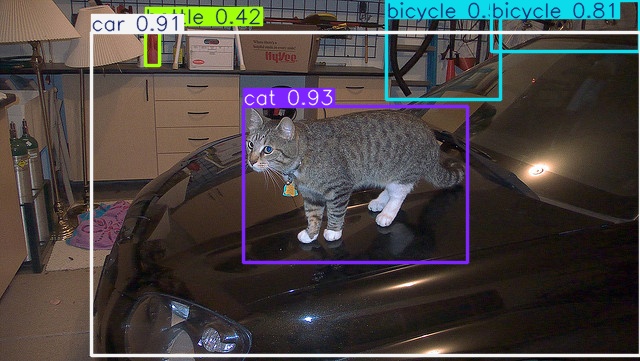} &
\includegraphics[width=0.26\textwidth]{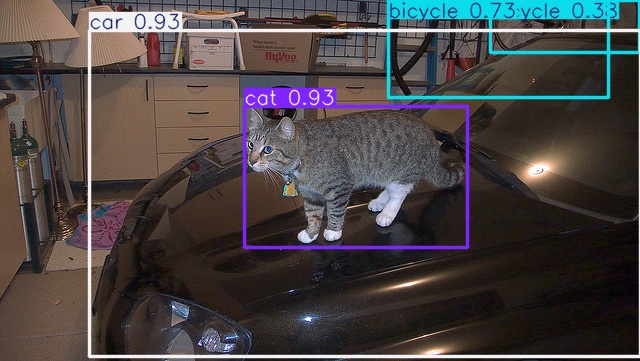} \\
% --- Row 6
\includegraphics[width=0.26\textwidth]{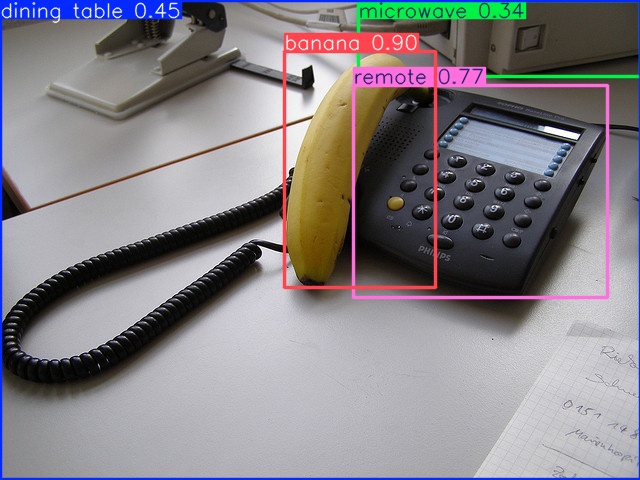} &
\includegraphics[width=0.26\textwidth]{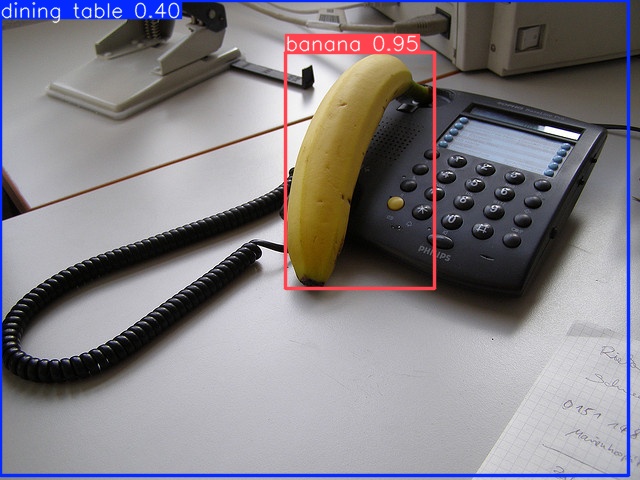} &
\includegraphics[width=0.26\textwidth]{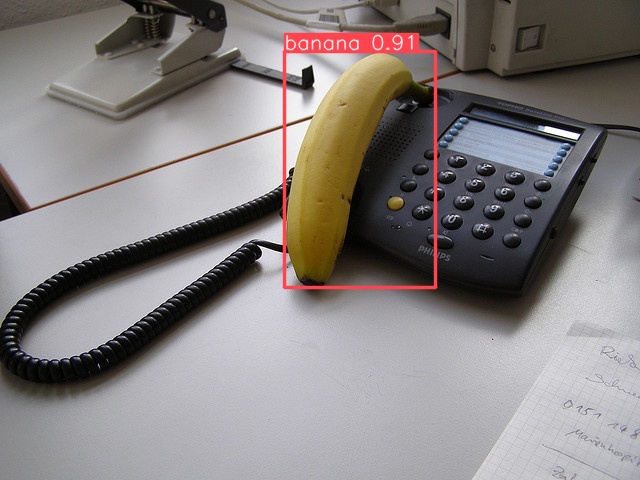} \\
% --- Row 7
\includegraphics[width=0.26\textwidth]{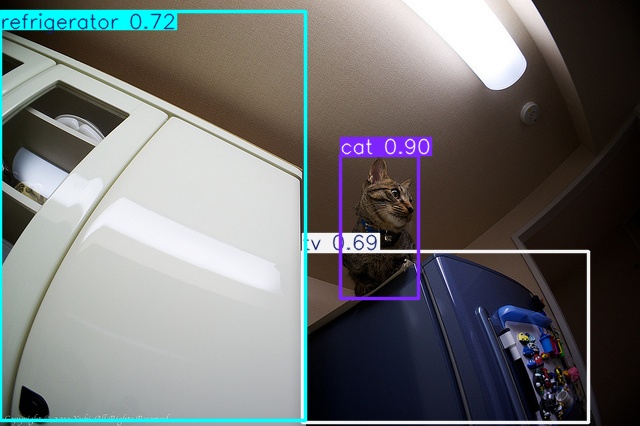} &
\includegraphics[width=0.26\textwidth]{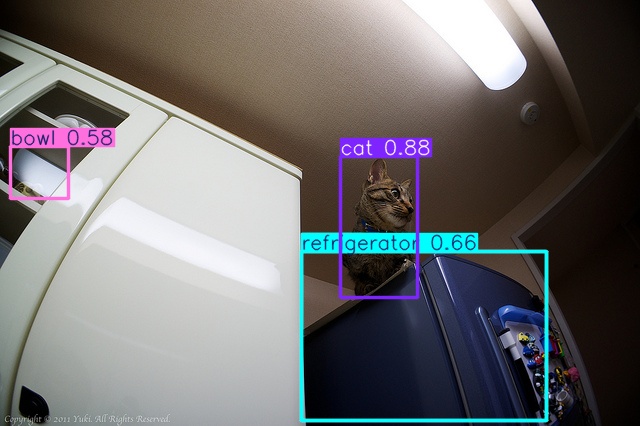} &
\includegraphics[width=0.26\textwidth]{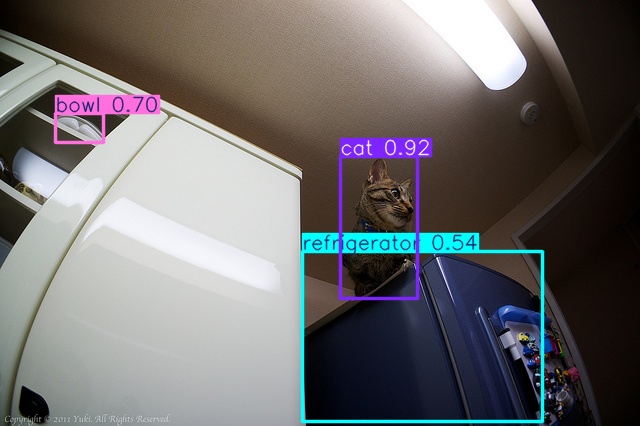} \\
% --- Row 8
\includegraphics[width=0.26\textwidth]{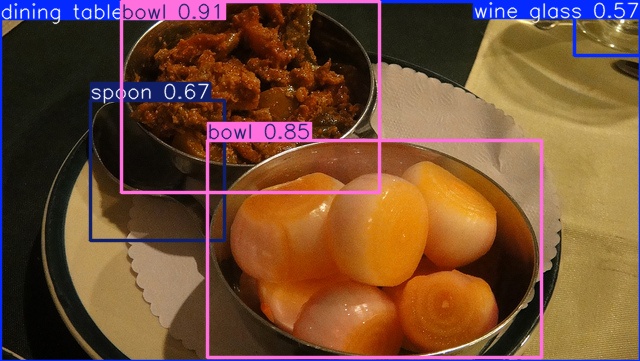} &
\includegraphics[width=0.26\textwidth]{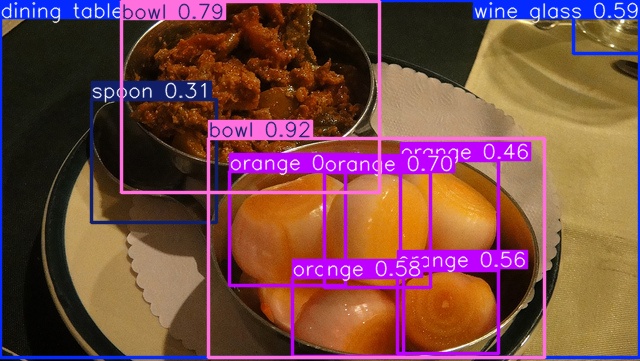} &
\includegraphics[width=0.26\textwidth]{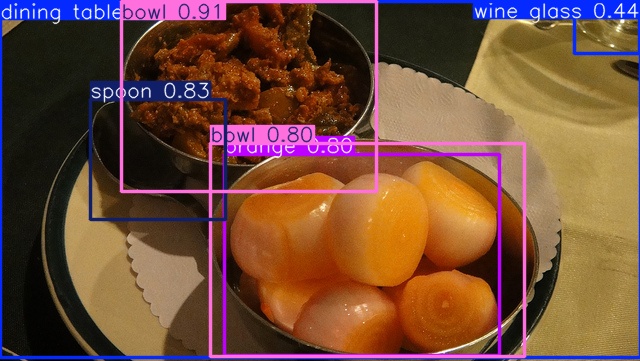} \\
\end{tabular}
\caption{Predictions of the top three 640x640 YOLO models on MS-COCO val2017 images: YOLOv8 SiLU (left), YOLOv10 Leaky ReLU (middle), and YOLOv10 SiLU (right).}
\end{figure*}
% ------------------ FIGURE Predictions ------------------

\subsection{Model Execution: Substitution of SiLU with Leaky ReLU}
In order to demonstrate the effectiveness of substituting SiLU activation with Leaky ReLU, we first tested the PyTorch models on MS-COCO val2017 dataset. We used the default YOLO pre-processing and post-processing steps, i.e., letterboxing is used for resizing the input images, and maximum classification score is evaluated on CPU. The average precision (AP) at various IoU thresholds and their mean (mAP) are given in the Table \ref{table:performance_results}. With Leaky ReLU, the YOLOv5, YOLOv8 and YOLOv10 models achieve mAP of 41.85\%, 47.30\%, 48.22\%, respectively. On the other hand, with SiLU, they score mAP of 43.77\%, 48.24\%, 48.88\%, respectively. When we compare the mAP scores between the same YOLO variants, we find that the models with SiLU activation outperform those with Leaky ReLU. However, the difference in mAP scores decreases for newer models: 1.92\%, 0.94\% and 0.66\% for YOLOv5, YOLOv8, and YOLOv10, respectively. Even though SiLU seems to better capture the underlying complexity of the data, the architectural improvements better fill the performance gap with each new YOLO version, dropping from nearly 2\% in YOLOV5 to 0.66\% in YOLOv10.

Furthermore, we extended our experiments by including the edge device models. First, all trained models were exported with 640x640 input size and converted to device-specific format. Next, we run the models on MS-COCO val2017 dataset. As previously stated, we used the default YOLO pre-processing and post-processing steps. The results can be found in the Table \ref{table:performance_results}. With Leaky ReLU, the YOLOv5, YOLOv8, and YOLOv10 models achieve mAP of 41.84\%, 42.90\%, 44.12\%, respectively, while with SiLU activation, they score mAP of 42.97\%, 44.80\%, 45.51\%, respectively.

\begin{figure}[t]
\centering
\begin{tikzpicture}
\begin{axis}[
    width=0.8\textwidth,
    height=0.5\textwidth,
    xlabel={IoU Threshold (\%)},
    ylabel={Change in AP After Model Conversion (\%)},
    xmin=50, xmax=95,
    ymin=-10, ymax=2,
    xtick={50,55,60,65,70,75,80,85,90,95},
    grid=both,
    grid style={line width=.1pt, draw=gray!10},
    major grid style={line width=.2pt,draw=gray!50},
    legend style={at={(0.5,-0.18)}, anchor=north, legend columns=3},
    legend cell align={left},
]

% v5_LReLU
\addplot[blue, mark=*, thick] coordinates {
    (50, -0.33)
    (55, -0.20)
    (60, -0.03)
    (65, 0.15)
    (70, 0.23)
    (75, 0.24)
    (80, 0.04)
    (85, -0.03)
    (90, -0.07)
    (95, -0.05)
};
\addlegendentry{YOLOv5\_LReLU}

% v8_LReLU
\addplot[green, mark=triangle*, thick] coordinates {
    (50, -0.43)
    (55, -1.00)
    (60, -1.61)
    (65, -2.52)
    (70, -3.87)
    (75, -5.65)
    (80, -6.51)
    (85, -8.00)
    (90, -8.49)
    (95, -5.87)
};
\addlegendentry{YOLOv8\_LReLU}

% v10_LReLU
\addplot[violet, mark=pentagon*, thick] coordinates {
    (50, -1.29)
    (55, -1.56)
    (60, -2.17)
    (65, -3.04)
    (70, -3.90)
    (75, -4.85)
    (80, -5.85)
    (85, -6.50)
    (90, -7.17)
    (95, -4.73)
};
\addlegendentry{YOLOv10\_LReLU}

% v5_SiLU
\addplot[red, mark=square*, thick] coordinates {
    (50, -0.84)
    (55, -0.47)
    (60, -0.17)
    (65, 0.26)
    (70, 0.38)
    (75, 0.08)
    (80, -0.89)
    (85, -1.42)
    (90, -2.52)
    (95, -2.44)
};
\addlegendentry{YOLOv5\_SiLU}

% v8_SiLU
\addplot[orange, mark=diamond*, thick] coordinates {
    (50, -0.11)
    (55, -0.59)
    (60, -1.20)
    (65, -2.11)
    (70, -3.00)
    (75, -4.00)
    (80, -5.23)
    (85, -6.44)
    (90, -7.09)
    (95, -4.72)
};
\addlegendentry{YOLOv8\_SiLU}

% v10_SiLU
\addplot[brown, mark=otimes*, thick] coordinates {
    (50, -0.55)
    (55, -1.10)
    (60, -1.52)
    (65, -2.40)
    (70, -3.38)
    (75, -4.10)
    (80, -5.08)
    (85, -5.46)
    (90, -5.90)
    (95, -4.23)
};
\addlegendentry{YOLOv10\_SiLU}

\end{axis}
\end{tikzpicture}
\captionsetup{skip=15pt}
\caption{AP differences between the device specific and PyTorch models across different IoU thresholds.}
\label{fig:ap_changes}
\end{figure}
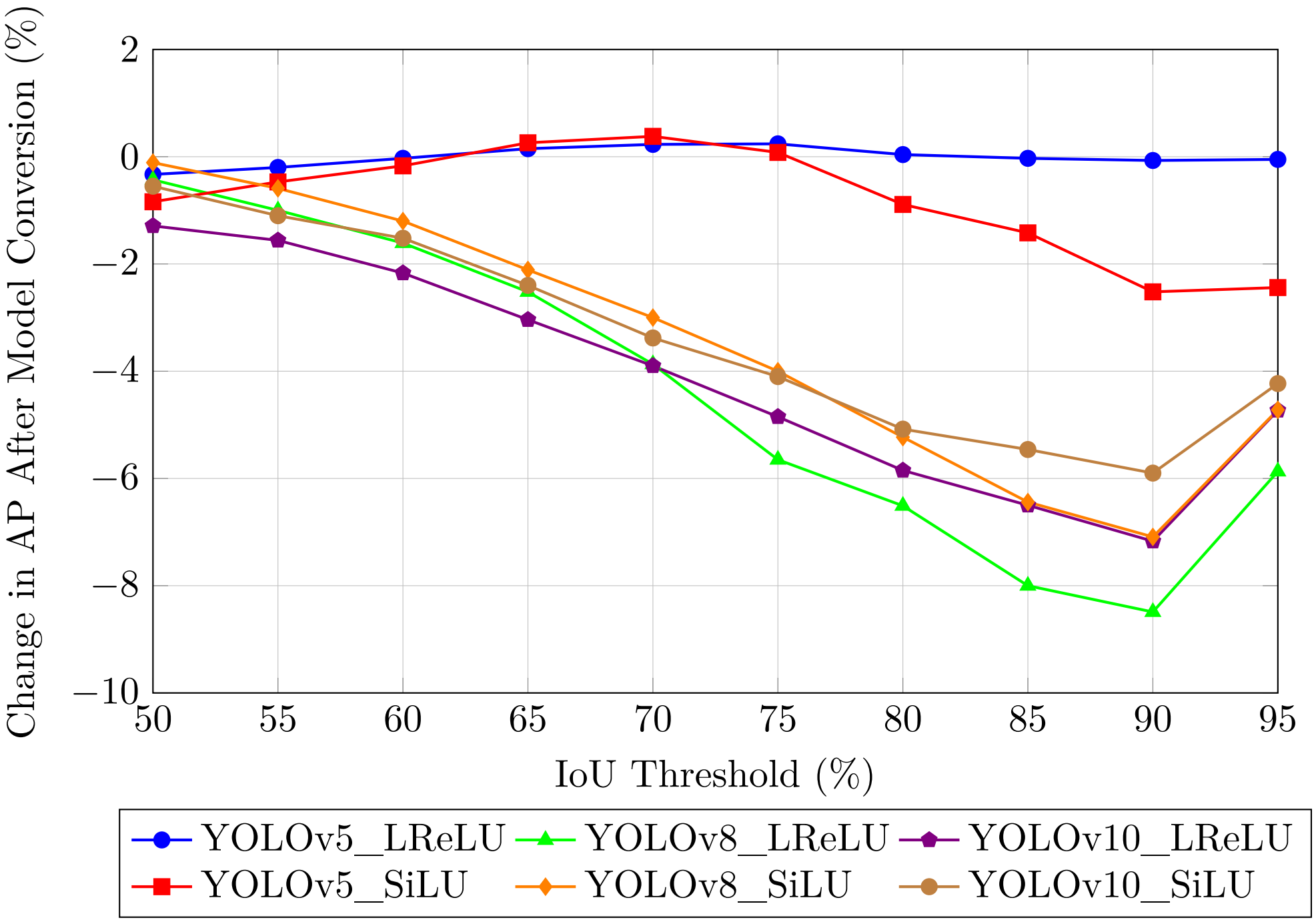

Considering the experimental results of the PyTorch and edge device models, we performed two comparative analyses. First, in order to analyze how YOLO models are affected under 8-bit quantization and layer fusion, we compared the PyTorch and edge device models of the same YOLO versions. For the YOLOv5, YOLOv8 and YOLOv10 models, mAP losses are 0.01\%, 4.40\%, and 4.10\% with Leaky ReLU, and 0.80\%, 3.44\%, and 3.37\% with SiLU, respectively. Unlike YOLOv5 models, YOLOv8 and YOLOv10 suffer a significant performance loss regardless of the preferred activation function. In order to find the reason behind these severe losses, we also analyzed the AP results. We observe that the $\mathrm{AP}_{50}$ losses for the YOLOv5, YOLOv8 and YOLOv10 models are 0.33\%, 0.43\%, and 1.29\% with Leaky ReLU, and 0.84\%, 0.11\%, and 0.55\% with SiLU, respectively. As demonstrated in the Figure \ref{fig:ap_changes}, the difference in AP between the PyTorch and edge device models gets larger as the IoU threshold increases. The severe discrepancy in the higher thresholds affects the final mAP. However, since 50\% IoU is emphasized in most applications, we assume that performance loss due to quantization and layer fusion is minimal for all YOLO versions.

% ------------------ TABLE AP ------------------
\begin{table*}[t]
\centering
\caption{Average precision results across different models and activations. Results are grouped under the same platform and input size. The highest 3 AP scores at each threshold are marked with upper indices.}
\label{table:performance_results}
\resizebox{\textwidth}{!}{%
\begin{tabular}{cc|ccccccccccc|cc}
\toprule
\textbf{Model} & \textbf{Activation} & $\mathrm{\textbf{AP}}_{\textbf{50}}$ & $\mathrm{\textbf{AP}}_{\textbf{55}}$ & $\mathrm{\textbf{AP}}_{\textbf{60}}$ & $\mathrm{\textbf{AP}}_{\textbf{65}}$ & $\mathrm{\textbf{AP}}_{\textbf{70}}$ & $\mathrm{\textbf{AP}}_{\textbf{75}}$ & $\mathrm{\textbf{AP}}_{\textbf{80}}$ & $\mathrm{\textbf{AP}}_{\textbf{85}}$ & $\mathrm{\textbf{AP}}_{\textbf{90}}$ & $\mathrm{\textbf{AP}}_{\textbf{95}}$ & $\mathrm{\textbf{mAP}}_{\textbf{50-95}}$ & \textbf{Input Size} & \textbf{Platform} \\
\midrule
YOLOv5m  & LReLU & 61.91 & 60.01 & 57.58 & 54.50 & 50.33 & 45.22 & 38.66 & 29.65 & 17.22 & 3.41 & 41.85 & 640x640 & PyTorch \\
YOLOv5m  & SiLU  & 63.51 & 61.32 & 58.64 & 55.44 & 51.69 & 46.92 & 40.68 & 32.54 & 21.10 & 5.86 & 43.77 & 640x640 & PyTorch \\
YOLOv8m  & LReLU & 63.70 & 62.28 & 60.59 & 58.55 & 55.51 & 51.80 & 45.49 & 38.02 & 26.75 & 10.30 & 47.30 & 640x640 & PyTorch \\
YOLOv8m  & SiLU  & 64.55\textsuperscript{\textbf{3}} & 63.05\textsuperscript{\textbf{3}} & 61.33\textsuperscript{\textbf{3}} & 59.27\textsuperscript{\textbf{3}} & 56.38\textsuperscript{\textbf{3}} & 52.49\textsuperscript{\textbf{2}} & 47.16\textsuperscript{\textbf{2}} & 39.56\textsuperscript{\textbf{2}} & 27.87\textsuperscript{\textbf{2}} & 10.78\textsuperscript{\textbf{1}} & 48.24\textsuperscript{\textbf{2}} & 640x640 & PyTorch \\
YOLOv10m & LReLU & 65.30\textsuperscript{\textbf{2}} & 63.64\textsuperscript{\textbf{2}} & 61.68\textsuperscript{\textbf{2}} & 59.34\textsuperscript{\textbf{2}} & 56.43\textsuperscript{\textbf{2}} & 52.32\textsuperscript{\textbf{3}} & 46.51\textsuperscript{\textbf{3}} & 38.83\textsuperscript{\textbf{3}} & 27.64\textsuperscript{\textbf{3}} & 10.55\textsuperscript{\textbf{3}} & 48.22\textsuperscript{\textbf{3}} & 640x640 & PyTorch \\
YOLOv10m & SiLU  & 65.81\textsuperscript{\textbf{1}} & 64.24\textsuperscript{\textbf{1}} & 62.24\textsuperscript{\textbf{1}} & 60.03\textsuperscript{\textbf{1}} & 57.14\textsuperscript{\textbf{1}} & 53.01\textsuperscript{\textbf{1}} & 47.50\textsuperscript{\textbf{1}} & 39.98\textsuperscript{\textbf{1}} & 28.06\textsuperscript{\textbf{1}} & 10.77\textsuperscript{\textbf{2}} & 48.88\textsuperscript{\textbf{1}} & 640x640 & PyTorch \\
\midrule
YOLOv5m & LReLU & 61.58 & 59.81 & 57.55 & 54.65 & 50.56 & 45.46 & 38.70 & 29.62 & 17.15 & 3.36  & 41.84 & 640x640 & Device \\
YOLOv5m & SiLU & 62.67 & 60.85 & 58.47 & 55.70 & 52.07 & 47.00 & 39.79 & 31.12 & 18.58 & 3.42 & 42.97 & 640x640 & Device \\
YOLOv8m & LReLU & 63.27 & 61.28 & 58.98 & 56.03 & 51.64 & 46.15 & 38.98 & 30.02 & 18.26 & 4.43 & 42.90 & 640x640 & Device \\
YOLOv8m & SiLU & 64.44\textsuperscript{\textbf{2}} & 62.46\textsuperscript{\textbf{2}} & 60.13\textsuperscript{\textbf{2}} & 57.16\textsuperscript{\textbf{2}} & 53.38\textsuperscript{\textbf{2}} & 48.49\textsuperscript{\textbf{2}} & 41.93\textsuperscript{\textbf{2}} & 33.12\textsuperscript{\textbf{2}} & 20.78\textsuperscript{\textbf{2}} & 6.06\textsuperscript{\textbf{2}} & 44.80\textsuperscript{\textbf{2}} & 640x640 & Device \\
YOLOv10m & LReLU & 64.01\textsuperscript{\textbf{3}} & 62.08\textsuperscript{\textbf{3}} & 59.51\textsuperscript{\textbf{3}} & 56.30\textsuperscript{\textbf{3}} & 52.53\textsuperscript{\textbf{3}} & 47.47\textsuperscript{\textbf{3}} & 40.66\textsuperscript{\textbf{3}} & 32.33\textsuperscript{\textbf{3}} & 20.47\textsuperscript{\textbf{3}} & 5.82\textsuperscript{\textbf{3}} & 44.12\textsuperscript{\textbf{3}} & 640x640 & Device \\
YOLOv10m & SiLU & 65.26\textsuperscript{\textbf{1}} & 63.14\textsuperscript{\textbf{1}} & 60.72\textsuperscript{\textbf{1}} & 57.63\textsuperscript{\textbf{1}} & 53.76\textsuperscript{\textbf{1}} & 48.91\textsuperscript{\textbf{1}} & 42.42\textsuperscript{\textbf{1}} & 34.52\textsuperscript{\textbf{1}} & 22.16\textsuperscript{\textbf{1}} & 6.54\textsuperscript{\textbf{1}} & 45.51\textsuperscript{\textbf{1}} & 640x640 & Device \\
\midrule
YOLOv5m & LReLU & 59.71 & 57.95 & 55.82 & 52.96 & 48.93 & 43.58 & 36.53 & 28.42 & 17.00 & 3.47 & 40.44 & 512x512 & Device \\
YOLOv5m & SiLU  & 61.39 & 59.52 & 57.21 & 54.32 & 50.36 & 45.64 & 38.65 & 30.61 & 18.95 & 4.72\textsuperscript{\textbf{3}} & 42.14 & 512x512 & Device \\
YOLOv8m & LReLU & 61.62 & 59.67 & 57.28 & 54.28 & 50.13 & 44.98 & 38.76 & 30.76 & 20.07\textsuperscript{\textbf{3}} & 5.58\textsuperscript{\textbf{1}} & 42.31 & 512x512 & Device \\
YOLOv8m & SiLU  & 62.38\textsuperscript{\textbf{3}} & 60.28\textsuperscript{\textbf{3}} & 58.01\textsuperscript{\textbf{3}} & 55.17\textsuperscript{\textbf{2}} & 51.21\textsuperscript{\textbf{2}} & 46.25\textsuperscript{\textbf{2}} & 40.04\textsuperscript{\textbf{2}} & 31.68\textsuperscript{\textbf{2}} & 20.16\textsuperscript{\textbf{2}} & 5.16\textsuperscript{\textbf{2}} & 43.03\textsuperscript{\textbf{2}} & 512x512 & Device \\
YOLOv10m & LReLU & 62.72\textsuperscript{\textbf{2}} & 60.69\textsuperscript{\textbf{2}} & 58.20\textsuperscript{\textbf{2}} & 55.09\textsuperscript{\textbf{3}} & 51.04\textsuperscript{\textbf{3}} & 45.93\textsuperscript{\textbf{3}} & 39.42\textsuperscript{\textbf{3}} & 30.76\textsuperscript{\textbf{3}} & 18.22 & 4.33 & 42.64\textsuperscript{\textbf{3}} & 512x512 & Device \\
YOLOv10m & SiLU & 62.98\textsuperscript{\textbf{1}} & 60.86\textsuperscript{\textbf{1}} & 58.54\textsuperscript{\textbf{1}} & 55.60\textsuperscript{\textbf{1}} & 52.05\textsuperscript{\textbf{1}} & 47.14\textsuperscript{\textbf{1}} & 40.81\textsuperscript{\textbf{1}} & 32.85\textsuperscript{\textbf{1}} & 20.20\textsuperscript{\textbf{1}} & 4.69 & 43.57\textsuperscript{\textbf{1}} & 512x512 & Device \\
\bottomrule
\end{tabular}%
}
\end{table*}
% ------------------ TABLE AP ------------------

Moreover, to verify our findings with PyTorch models, we compared the performances of the edge device models between the same YOLO variants. We find that the models with SiLU once again outperform by 1.13\%, 1.90\%, and 1.39\% for YOLOv5, YOLOv8 and YOLOv10, respectively. Consistent with the PyTorch models, the mAP losses caused by the activation function change are all below 2\%.

Finally, we measured the inference speed of the edge device models with the default pre-processing and post-processing steps. The results are given in the Table \ref{table:inference_results}. The inference speeds of the YOLOv5, YOLOv8, and YOLOv10 models are 49.42 ms, 214.23 ms, and 203.61 ms with Leaky ReLU, and 102.79 ms, 216.19 ms, and 204.62 ms with SiLU, respectively. We observe that the inference speed is the same for both activation functions in the YOLOv8 and YOLOv10 models, whereas YOLOv5 runs 2 times faster with Leaky ReLU.

\subsection{Pre-processing: Substitution of Letterboxing with Plain Rescale}
In order to demonstrate the effectiveness of using smaller model input size, the trained models were exported with 512x512 and converted to the device-specific format. Next, we run the models on MS-COCO val2017 dataset. As previously stated, we used the default YOLO pre-processing and post-processing steps. With Leaky ReLU, the YOLOv5, YOLOv8, and YOLOv10 models achieve mAP of 40.44\%, 42.31\%, 42.64\%, respectively, whereas with SiLU, they score mAP of 42.14\%, 43.03\%, 43.57\%, respectively. We observe that when the input size is set to 512x512 instead of 640x640, the mAP losses due to model conversion increase by 1.40\%, 0.59\%, 1.48\% with Leaky ReLU and 0.83\%, 1.77\%, 1.94\% with SiLU activation in the YOLOv5, YOLOv8, and YOLOv10 models, respectively.

% ------------------ GRAPH AP Changes ------------------
% ------------------ GRAPH AP Changes ------------------

Next, we measured the inference speed of the 512x512 device models with the default YOLO pre-processing and post-processing steps. The results can be found in the Table \ref{table:inference_results}. The inference speeds of the YOLOv5, YOLOv8 and YOLOv10 models are 29.84 ms, 137.58 ms, and 132.93 ms with Leaky ReLU, and 60.60 ms, 139.95 ms, and 134.99 ms with SiLU activation, respectively. We observe that the inference speed is 1.58 times faster on average for the aforementioned six models, which is consistent with the change in the input size, i.e. 640x640 images are 1.56 times larger than 512x512 images. As a result, we can run YOLO models 1.58 times faster by just decreasing the input size from 640x640 to 512x512 and sacrificing only 1\% to 2\% mAP score.

Moreover, letterboxing is only necessary when the input images have different aspect ratios as in the MS-COCO datasets. However, we assume a fixed input image size for our real-time edge device system. Therefore, we can omit the zero padding as it enlarges the model input size and, in return, increases the inference latency. In order to demonstrate the effectiveness of removing letterboxing, the trained models were exported with 512x288 input size, which has the same aspect ratio as the Full-HD resolution. Next, we converted the models to device-specific format and measured the real-time inferences. The inference speeds of the YOLOv5, YOLOv8, and YOLOv10 models are 20.55 ms, 81.44 ms, and 76.57 ms with Leaky ReLU, and 37.06 ms, 82.29 ms, and 76.32 with SiLU activation, respectively. We find that the inference speed is 2.63 times faster on average compared to 640x640 device models, which is also consistent with the change in the input size, i.e. 640x640 images are 2.77 times larger than 512x288 images. As a result, we can extend our temporal gain by removing the unnecessary zero paddings and decreasing the input size from 640x640 to 512x288. By reducing the model input size, YOLO models can be executed 2.63 times faster in exchange of 1\% to 2\% mAP score.

% ------------------ TABLE Inference Results ------------------
\begin{table*}[t]
\centering
\caption{Model execution and post-processing latencies across different models with proposed changes.}
\label{table:inference_results}
\scriptsize
\setlength{\tabcolsep}{4pt} % reduce column spacing
\begin{tabular}{ccccccc}
\toprule
\parbox[c][2.5em][c]{1.5cm}{\centering \textbf{Model}} &
\parbox[c][2.5em][c]{1.5cm}{\centering \textbf{Activation}\\\textbf{Function}} &
\parbox[c][2.5em][c]{1.5cm}{\centering \textbf{Input}\\\textbf{Size}} &
\parbox[c][2.5em][c]{2cm}{\centering \textbf{ArgMax}\\\textbf{Integrated}} &
\parbox[c][2.5em][c]{2cm}{\centering \textbf{Model Execution}\\\textbf{(ms)}} &
\parbox[c][2.5em][c]{2.5cm}{\centering \textbf{Post-processing}\\\textbf{(ms)}} &
\parbox[c][2.5em][c]{1.5cm}{\centering \textbf{Total}\\\textbf{(ms)}} \\
\midrule
YOLOv5m  & LReLU & 640x640 & False & 34.28\textsuperscript{\textbf{1}} & 15.14 & 49.42\textsuperscript{\textbf{2}} \\
YOLOv5m  & SiLU  & 640x640 & False & 87.22 & 15.57 & 102.79 \\
YOLOv8m  & LReLU & 640x640 & False & 56.22 & 158.01 & 214.23 \\
YOLOv8m  & LReLU & 640x640 & True  & 57.28 & 2.55 & 59.83 \\
YOLOv8m  & SiLU  & 640x640 & False & 56.89 & 159.30 & 216.19 \\
YOLOv8m  & SiLU  & 640x640 & True  & 57.39 & 2.47\textsuperscript{\textbf{3}} & 59.86 \\
YOLOv10m & LReLU & 640x640 & False & 45.98\textsuperscript{\textbf{2}} & 157.63 & 203.61 \\
YOLOv10m & LReLU & 640x640 & True  & 46.25\textsuperscript{\textbf{3}} & 2.45\textsuperscript{\textbf{2}} & 48.70\textsuperscript{\textbf{1}} \\
YOLOv10m & SiLU  & 640x640 & False & 46.73 & 157.89 & 204.62 \\
YOLOv10m & SiLU  & 640x640 & True  & 47.73 & 2.40\textsuperscript{\textbf{1}} & 50.12\textsuperscript{\textbf{3}} \\
\midrule
YOLOv5m  & LReLU & 512x512 & False & 19.63\textsuperscript{\textbf{1}} & 10.21 & 29.84\textsuperscript{\textbf{1}} \\
YOLOv5m  & SiLU  & 512x512 & False & 49.84 & 10.76 & 60.60 \\
YOLOv8m  & LReLU & 512x512 & False & 33.43 & 104.15 & 137.58 \\
YOLOv8m  & LReLU & 512x512 & True  & 33.64 & 1.89 & 35.53 \\
YOLOv8m  & SiLU  & 512x512 & False & 35.60 & 104.35 & 139.95 \\
YOLOv8m  & SiLU  & 512x512 & True  & 35.77 & 1.86\textsuperscript{\textbf{3}} & 37.64 \\
YOLOv10m & LReLU & 512x512 & False & 28.54\textsuperscript{\textbf{2}} & 104.38 & 132.93 \\
YOLOv10m & LReLU & 512x512 & True  & 28.70\textsuperscript{\textbf{3}} & 1.57\textsuperscript{\textbf{1}} & 30.27\textsuperscript{\textbf{2}} \\
YOLOv10m & SiLU  & 512x512 & False & 30.61 & 104.38 & 134.99 \\
YOLOv10m & SiLU  & 512x512 & True  & 31.01 & 1.69\textsuperscript{\textbf{2}} & 32.70\textsuperscript{\textbf{3}} \\
\midrule
YOLOv5m  & LReLU & 512x288 & False & 11.97\textsuperscript{\textbf{1}} & 8.59 & 20.55 \\
YOLOv5m  & SiLU  & 512x288 & False & 27.70 & 9.37 & 37.06 \\
YOLOv8m  & LReLU & 512x288 & False & 18.86 & 62.58 & 81.44 \\
YOLOv8m  & LReLU & 512x288 & True  & 19.04 & 1.49\textsuperscript{\textbf{3}} & 20.53\textsuperscript{\textbf{3}} \\
YOLOv8m  & SiLU  & 512x288 & False & 19.14 & 63.15 & 82.29 \\
YOLOv8m  & SiLU  & 512x288 & True  & 19.36 & 1.58 & 20.94 \\
YOLOv10m & LReLU & 512x288 & False & 16.09\textsuperscript{\textbf{2}} & 60.48 & 76.57 \\
YOLOv10m & LReLU & 512x288 & True  & 16.24 & 0.94\textsuperscript{\textbf{2}} & 17.18\textsuperscript{\textbf{2}} \\
YOLOv10m & SiLU  & 512x288 & False & 16.15\textsuperscript{\textbf{3}} & 60.18 & 76.32 \\
YOLOv10m & SiLU  & 512x288 & True  & 16.24 & 0.89\textsuperscript{\textbf{1}} & 17.14\textsuperscript{\textbf{1}} \\
\bottomrule
\end{tabular}%
\end{table*}
% ------------------ TABLE Inference Results ------------------

\subsection{Post-processing: Model Integration of Maximum Classification Score Evaluation}
Despite the accelerations gained from the previous methods, the YOLOv8 and YOLOv10 models are still slow. Even with 512x288 images, they run 12 and 13 FPS, respectively. On the other hand, YOLOv5 models with SiLU and Leaky ReLU activations are much faster, e.g. they run 27 and 49 FPS, respectively. The difference comes from the fact that the objectness score is only present in the YOLOv5 output. By solely checking the objectness score, most bounding boxes can be discarded and the maximum classification score evaluation can be carried out for only a small number of valid bounding boxes. In the case of YOLOv8 and YOLOv10, the maximum classification score should be evaluated for all the bounding boxes so that they can be considered valid or not. When the number of classes is high, as in the MS-COCO dataset, the comparison between all class scores takes a long time and reduces the overall FPS. Since NPUs are specialized units for calculating large numbers in parallel, they can find the maximum element in an array faster than CPUs. Consequently, the maximum classification evaluation is appended to the end of our YOLOv8 and YOLOv10 models so that it is performed on NPU instead of independently on CPU. Moreover, together with the 4 bounding-box coordinates, only the mawximum classification score and its class index are shared, and the model output size decreases from \texttt{[batch\_size, grid\_size, 4+num\_classes]} to \texttt{[batch\_size, grid\_size, 6]}.

In order to demonstrate the effectiveness of evaluating the maximum class scores on NPU, we modified our YOLOv8 and YOLOv10 models and appended with additional argmax and max layers. After converting them to device-specific format, we run the models and measured their real-time inferences. Experiment results are given in Table \ref{table:inference_results}. For YOLO models with input size 512x288, 512x512, and 640x640, argmax and max layers marginally increase the model execution time by 0.16 ms, 0.24 ms, and 0.71 ms on average, while the post-processing stage is accelerated by 60.39 ms, 102.52 ms, and 155.69 ms on average, respectively. Consequently, regardless of the input size, the argmax-integrated YOLOv8 and YOLOv10 models run 3.78 and 4.28 times faster on average.

%-------------------------------------------------------------------------------------------------------------------

% ------------------ GRAPH Speed vs Performance ------------------
\begin{figure}[bt]
    \centering
    \begin{tikzpicture}
        \begin{axis}[
            width=12cm, height=8cm,
            xlabel={Total Inference Time (ms)},
            ylabel={mAP (\%)},
            legend columns=4, % split into 4 columns
            legend style={
                at={(0.5,-0.2)}, % below the plot
                anchor=north, 
                draw=none,        % optional: remove box
                column sep=0.2cm, % space between columns
                font=\footnotesize
            },
            grid=both,
            grid style={line width=.1pt, draw=gray!10},
            major grid style={line width=.2pt,draw=gray!50},
        ]
        % v5 lrelu rescale
        \addplot[green!80!black, mark=triangle*, mark size=3pt, mark options={draw=black, line width=0.8pt}] coordinates {(20.55,40.44)};
        \addlegendentry{v5 lrelu rescale}

        % v5 silu rescale
        \addplot[green!80!black, mark=square*, mark size=3pt, mark options={draw=black, line width=0.8pt}] coordinates {(37.06,42.14)};
        \addlegendentry{v5 silu rescale}

        % v5 lrelu letterbox
        \addplot[green!80!black, mark=triangle*, mark size=3pt] coordinates {(29.84,40.44)};
        \addlegendentry{v5 lrelu letterbox}

        % v5 silu letterbox
        \addplot[green!80!black, mark=square*, mark size=3pt] coordinates {(60.60,42.14)};
        \addlegendentry{v5 silu letterbox}

        % v8 lrelu rescale
        \addplot[cyan!50, mark=triangle*, mark size=3pt, mark options={draw=black, line width=0.8pt}] coordinates {(81.44,42.31)};
        \addlegendentry{v8 lrelu rescale}

        % v8* lrelu rescale
        \addplot[cyan, mark=triangle*, mark size=3pt, mark options={draw=black, line width=0.8pt}] coordinates {(20.53,42.31)};
        \addlegendentry{v8* lrelu rescale}

        % v8 lrelu letterbox
        \addplot[cyan!50, mark=triangle*, mark size=3pt] coordinates {(137.58,42.31)};
        \addlegendentry{v8 lrelu letterbox}

        % v8* lrelu letterbox
        \addplot[cyan, mark=triangle*, mark size=3pt] coordinates {(35.53,42.31)};
        \addlegendentry{v8* lrelu letterbox}

        % v8 silu rescale
        \addplot[cyan!50, mark=square*, mark size=3pt, mark options={draw=black, line width=0.8pt}] coordinates {(82.29,43.03)};
        \addlegendentry{v8 silu rescale}

        % v8* silu rescale
        \addplot[cyan, mark=square*, mark size=3pt, mark options={draw=black, line width=0.8pt}] coordinates {(20.94,43.03)};
        \addlegendentry{v8* silu rescale}

        % v8 silu letterbox
        \addplot[cyan!50, mark=square*, mark size=3pt] coordinates {(139.95,43.03)};
        \addlegendentry{v8 silu letterbox}

        % v8* silu letterbox
        \addplot[cyan, mark=square*, mark size=3pt] coordinates {(37.64,43.03)};
        \addlegendentry{v8* silu letterbox}

        % v10 lrelu rescale
        \addplot[red!35, mark=triangle*, mark size=3pt, mark options={draw=black, line width=0.8pt}] coordinates {(76.57,42.64)};
        \addlegendentry{v10 lrelu rescale}

        % v10* lrelu rescale
        \addplot[red, mark=triangle*, mark size=3pt, mark options={draw=black, line width=0.8pt}] coordinates {(17.18,42.64)};
        \addlegendentry{v10* lrelu rescale}

        % v10 lrelu letterbox
        \addplot[red!35, mark=triangle*, mark size=3pt] coordinates {(132.93,42.64)};
        \addlegendentry{v10 lrelu letterbox}

        % v10* lrelu letterbox
        \addplot[red, mark=triangle*, mark size=3pt] coordinates {(30.27,42.64)};
        \addlegendentry{v10* lrelu letterbox}

        % v10 silu rescale
        \addplot[red!35, mark=square*, mark size=3pt, mark options={draw=black, line width=0.8pt}] coordinates {(76.32,43.57)};
        \addlegendentry{v10 silu rescale}

        % v10* silu rescale
        \addplot[red, mark=square*, mark size=3pt, mark options={draw=black, line width=0.8pt}] coordinates {(17.14,43.57)};
        \addlegendentry{v10* silu rescale}

        % v10 silu letterbox
        \addplot[red!35, mark=square*, mark size=3pt] coordinates {(134.99,43.57)};
        \addlegendentry{v10 silu letterbox}

        % v10* silu letterbox
        \addplot[red, mark=square*, mark size=3pt] coordinates {(32.70,43.57)};
        \addlegendentry{v10* silu letterbox}

    \end{axis}
    \end{tikzpicture}
    \caption{Comparison of YOLO models in terms of total inference latency and mAP. Input size is 512x512 for letterboxing and 512x288 for rescaling. Model versions are indicated by color (YOLOv5: green, YOLOv8:blue, YOLOv10:red), activation functions by shape (Leaky ReLU: triangle, SiLU: square), the use of rescaling by circles around the markers, and the integration of argmax by a darker shade and an asterisk in the legend.}
    \label{fig:overall_plot}
\end{figure}
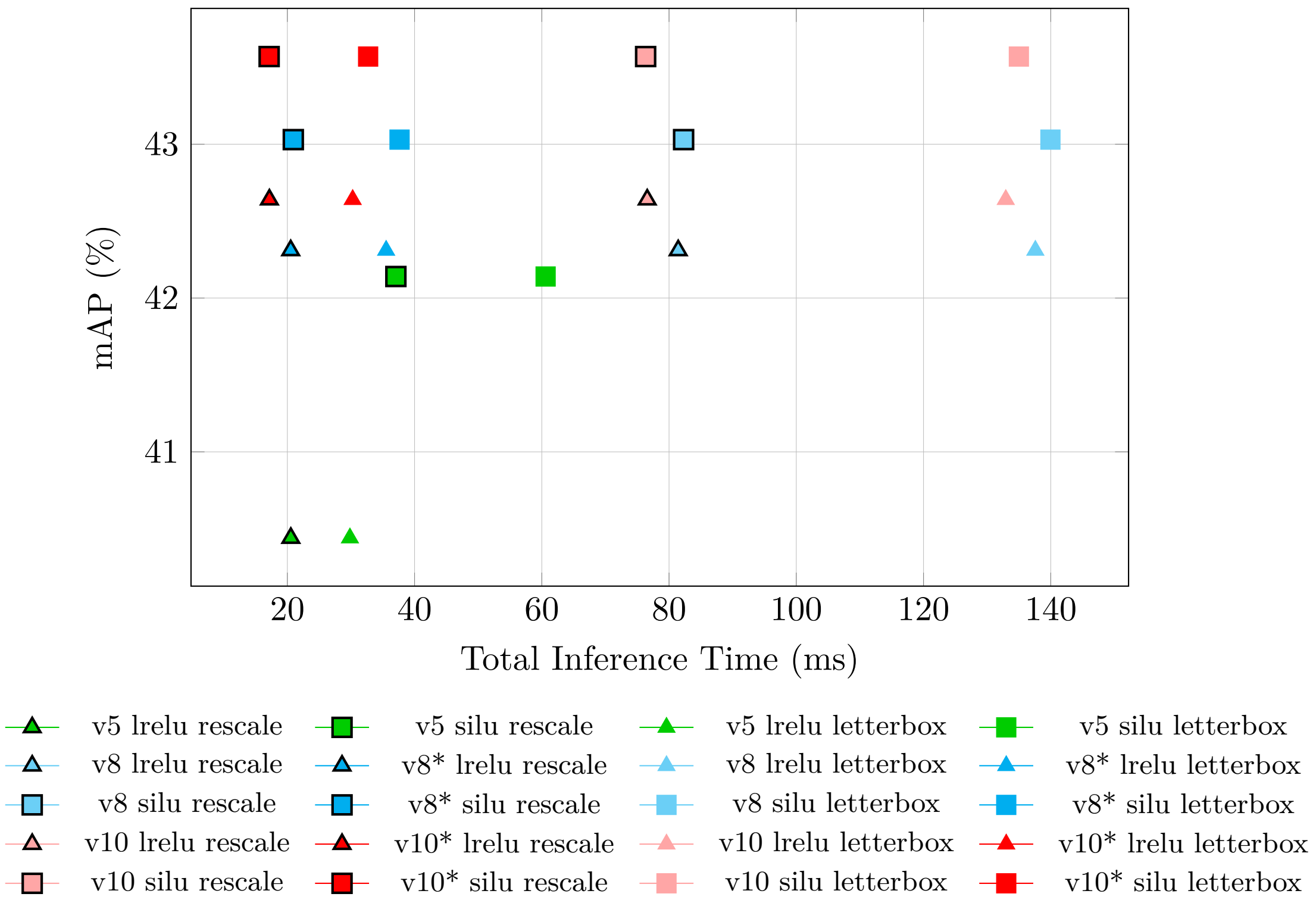
% ------------------ GRAPH Speed vs Performance ------------------

\section{CONCLUSIONS}
In this paper, we presented a comprehensive study on the optimization of YOLO pipeline for real-time object detection on edge devices with NPU support. We examined the pipeline in three main aspects: pre-processing optimization, activation function substitution, and post-processing acceleration. The experimental results revealed a number of important conclusions.

First, we demonstrated that substitution of SiLU activation with Leaky ReLU yields marginal performance loss in terms of mean Average Precision (mAP). However, this loss decreases with newer models, dropping from 1.92\% in YOLOv5 to just 0.66\% in YOLOv10. On the other hand, this substitution results in a drastic acceleration for YOLOv5, doubling its total inference speed. For newer models (YOLOv8 and YOLOv10), the choice of activation function had a negligible impact on latency, suggesting that Leaky ReLU can be a practical alternative of SiLU in certain architectures.

Second, our results show that reduction in the model input size is an effective and model-agnostic strategy for model acceleration. By decreasing the input resolution from 640x640 to 512x512, we achieved a 1.58x speedup with only 1-2\% drop in mAP. Furthermore, for systems with fixed input image size, substitution of letterboxing with rescaling to a resolution that preserves the original aspect ratio yields additional acceleration. By setting the model input size to 512x288 for 1920x1080 images, we achieved a 2.63x speedup with a similarly marginal drop in performance. This trade-off is highly favorable for real-time scenarios.

Finally, we addressed a major bottleneck in the post-processing stage of anchor-free YOLO models, YOLOv8 and YOLOv10. By performing argmax and max operations on classification scores inside the detection model, we moved the computationally expensive, yet parallelizable, post-processing step from CPU to the more efficient NPU. This optimization drastically reduced the post-processing latency and achieved an average speedup of 3.78x and 4.28x for YOLOv8 and YOLOv10 models, respectively.

Taken together, the experimental results of 512x512 and 512x288 YOLO models are shown in Figure \ref{fig:overall_plot}. By using rescaling and model-integrated evaluation of maximum class score, we reduced the inference latency from 134.99 ms to 17.14 ms (a 7.88x speedup) for YOLOv10, and from 139.95 ms to 20.94 ms (a 6.68x speedup) for YOLOv8. The use of rescaling and Leaky ReLU activation lowered the YOLOv5 latency from 60.60 ms to 20.55 ms, achieving a 2.95x acceleration at a cost of 1.7\% drop in mAP.

In summary, our findings indicate that the most effective strategy to effectively run real-time object detection pipelines on edge devices requires a holistic approach: selection of appropriate models, optimizing the model input size, and leveraging the hardware capabilities for parallelizable CPU operations. For future work, these optimization methods could be applied to different architectures and evaluated across a wider range of edge platforms.

%-------------------------------------------------------------------------------------------------------------------

% References
\bibliography{report} % bibliography data in report.bib
\bibliographystyle{spiebib} % makes bibtex use spiebib.bst

\end{document}